# Can we make AI laugh? Comparing funniness ratings given by humans and machines

**Joe Toplyn**
Semantic AI and Creativity Lab, East Texas A&M University, USA
Twenty Lane Media, LLC, USA
joetoplyn@twentylanemedia.com

**Ori Amir** (corresponding author)
Computational Social Science (MACSS), University of Chicago, USA
oamir@uchicago.edu

Abstract

*A conversational AI system is perceived as more humanlike when it exhibits a sense of humour. To achieve this, the system must not only generate humorous utterances but also recognise them and assess how funny a typical human would find them, enabling appropriate reactions to them. While prior work has advanced binary humour detection, little progress has been made in developing robust automated systems to measure the degree of funniness. To address this research gap, this paper compares methods for measuring how funny short texts are likely to be perceived by typical American adults. Those methods include numerical ratings by crowdsourced human evaluators, by naive and humour-theory-specific large language models, and by a hybrid AI system introduced in this paper, Witrater, which achieved the strongest overall agreement with the JEST funniness benchmark, ranking first on quadratic weighted $\kappa$ and among the top AI systems on Spearman’s $\rho$. Additionally, our findings suggest that AI systems could assess the perceived funniness of short texts more effectively than crowdsourced human evaluators in some contexts, potentially advancing the development of conversational systems that can mimic a sense of humour so as to enhance human–computer interaction.*

## 1. Introduction

Giving a machine a sense of humour has often been regarded as an AI-complete problem (Hurley et al., 2011; Kalloniatis & Adamidis, 2024; Winters, 2021). Nevertheless, that problem needs a solution because the ability to exhibit a sense of humour is an important trait in effective conversational AI systems (Clark et al., 2019; Kang et al., 2017; Nijholt et al., 2017; Quan et al., 2025). In a conversational AI system, a humanlike sense of humour means being able to both automatically generate jokes and to automatically detect them and rate them in terms of perceived funniness. Funniness ratings are essential because they determine what type and degree of humour response to provide; laughter intensity has been shown to correlate strongly with humour ratings (McKeown & Curran, 2015; Mittal et al., 2021; Toplyn & Amir, 2025). Despite the need for AI systems that can accurately evaluate the perceived funniness of a conversational utterance, relatively little progress has been made in developing those systems. This paper fills that research gap.

## 1.1. Related work

Work related to identifying a robust automated system to measure the perceived funniness of a conversational utterance falls in two areas: automated systems for evaluating humour and methods of obtaining human annotations of funniness.

### *1.1.1. Automated systems for evaluating humour*

Automated systems have been used to explain why jokes are funny (Hessel et al., 2023; Loakman et al., 2025; Narad et al., 2025; Sun et al., 2022; Zhou et al., 2025). But that ability is different from the ability to detect whether a given text is a joke and, if it is a joke, to assess its perceived funniness.

Other work has treated the detection of humour in short texts as a binary classification task (Avetisyan et al., 2023; Baranov et al., 2023; Chen & Soo, 2018; Jain, 2025; Kalloniatis & Adamidis, 2024; Khurana et al., 2024; Lemmens & De Marez, 2026; Liu et al., 2018; Weller & Seppi, 2019; Xie et al., 2021; Xu et al., 2024). But most of those binary joke detectors have notable limitations because they apparently operate by identifying surface-level features of jokes rather than understanding what makes jokes funny (Winters, 2021; Zangari et al., 2025). One exception is De Marez et al. (2024), which uses humour theory to accomplish binary humour detection. In any event, a method for binary joke detection would be of limited use in a conversational system, which would ideally modulate its humour response according to the funniness of the input.

Rosenbusch & Visser (2023) used machine learning techniques to predict the appreciation of humour in short texts. Other researchers have used large language models (LLMs) as judges to automatically evaluate jokes. Dogra et al. (2025) used transformer-based models to evaluate how well LLM-generated jokes would have been received on the Reddit subreddit r/Jokes. Quan et al. (2025) used LLMs to identify the humour style of human-written statements. Góes et al. (2022) rated the funniness of jokes by aggregating the votes of the LLM GPT-3 when prompted to have four different humour types and then comparing the results to the ratings given by humans. Góes et al. (2023) used the LLM GPT-4 to evaluate the funniness of jokes based on rankings instead of individual scores and compared the rankings to those of human judges. Trott et al. (2025) used LLMs to rate the funniness of single-sentence “one-liner” jokes and then compared their performance to that of humans.

Nevertheless, relatively little work has been done on the challenging task of identifying a robust system for automatically rating the funniness of a two-part text similar to a turn in a conversation. Identifying such a system was the primary goal of this paper.

### *1.1.2. Methods of obtaining human annotations of funniness*

The secondary goal of this paper was to determine whether an automatic funniness-rating system could be used effectively instead of slower and more-expensive human annotation to evaluate the performance of automated joke generators, thereby facilitating their development (Góes et al., 2023). Funniness is not the only property of generated jokes that calls for automated assessment; methods for scoring their originality have also been proposed (Amir, 2025; Amir et al., 2026). This goal raises the question of what methods could be used to obtain human annotations of the funniness of the output of joke generators. Kalloniatis & Adamidis (2024) lists three methods used by researchers in humour recognition to obtain annotated data: manual annotation, distant supervision, and crowdsourcing.

**Manual annotation**, performed by human domain experts, is relatively resource-intensive with respect to time and money (Mihalcea & Chklovski, 2003). This makes it a suboptimal way to evaluate large quantities of joke generator output.

**Distant supervision** uses datasets that are already annotated, such as tweets collected from Twitter (now X) that are labelled with the hashtag #humor (Reyes et al., 2012). Because distant supervision would be of little use in rating the funniness of texts not included in the dataset, it, too, was disregarded in this paper.

**Crowdsourcing**, often through an online platform, is the third method used to obtain annotated data. Chiruzzo et al. (2020) used crowdsourced annotators who visited a particular web page to rate humorous Spanish tweets for funniness on a five-point scale. Meaney et al. (2021) used annotators on the Prolific platform to rate the humour of texts on a scale of 1 to 5. But Amazon Mechanical Turk (MTurk) appears to be the platform used most often for rating humour. Here are some papers in which MTurk workers were used to evaluate humour data: Braslavski et al. (2018), to rate two-turn dialogue jokes on a scale from 1 to 4; Chandrasekaran et al. (2016), to rate the funniness of scenes on a scale of 1 to 5; Ezrina & Valian (2023), to judge whether short texts are funny or not funny; Gorenz & Schwarz (2024), to rate the funniness of human-produced and AI-produced texts on a scale from 0 to 6; Hossain et al. (2017), to rate the funniness of Mad Lib-like stories on a scale from 0 to 3; Hossain et al. (2019), to rate edited news headlines for funniness on a scale from 0 to 3; Jain et al. (2025), to rate images for funniness on a scale of 1 to 10; Kao et al. (2016), to rate sentences containing puns for funniness on a scale from 1 to 7; McKeown & Curran (2015), to rate the intensity of laughter on a ten-point scale; Shahaf et al. (2015), to rank cartoon captions by funniness; Weller & Seppi (2019), to identify humorous jokes; and Yamane et al. (2021), to rank machine-generated jokes from best to worst. To compute text funniness, the majority of those studies relied on the average funniness ratings across participants. A few used forced choice, asking which one of several stimuli is funnier (Shahaf et al., 2015; Yamane et al., 2021), and one study relied on the mode, meaning the consensus or most frequent rating (Jain et al., 2025).

Based on the above, it is clear that crowdsourcing would be the most frequently used method of rating the funniness of computational humour generators such as those discussed by Amin & Burghardt (2020). Because, to the best of our knowledge, MTurk is the most frequently cited crowdsourcing platform used for rating humour, we included it in this study so that we could compare its performance to that of automated methods for evaluating computational joke generators.

Having identified the need for an automated system for accurately rating the funniness of short texts similar to those found in conversations, we found such a system by evaluating a range of candidates as described in the following section.

## 2. Methods

In this section we will introduce the systems for rating the funniness of short, conversational texts that we evaluated. We considered human-powered systems, machine-powered systems, and a neural-symbolic hybrid system. We made the simplifying decision to focus on systems that would be useful for measuring the funniness of utterances in conversational AI systems intended for typical American adults. By "typical American adults," we mean listeners or readers who (a) possess native fluency in idiomatic American English, including slang and wordplay; (b) share a pool of common knowledge and cultural references that most people growing up in the U.S. possess; (c) have mainstream standards of humour appropriateness, rejecting both overly sanitised or juvenile jokes and those that are so offensive as to be socially unacceptable in broad public discourse; (d) can easily and quickly resolve standard comic incongruities; and (e) can appreciate universally accessible jokes rather than only jokes that require specialised knowledge or a niche sensibility.

That simplifying decision led us to evaluate systems that could rate the funniness of short texts in American English, each of which would consist of (1) a sentence that could function as either an utterance in a conversation or the setup of a joke, followed by (2) a sentence that could function as either a response to the utterance or a punch line of the joke. This text structure reflects the similarity in form between a one-liner joke and a witticism, a type of humorous response in a conversation. The difference is that, in a one-liner, the joke deliverer controls both the setup and the punch line, whereas in a witticism, the joke deliverer responds to the previous speaker’s utterance by using it as the setup for a spontaneous punch line (Dynel, 2009).

**Table 1.** Examples of texts and ratings in the JEST benchmark.

| Text | Rating |
| --- | --- |
| Parents are pushing for healthier food in school cafeterias. Makes sense – kids spend so much time at school, they might as well eat better. | 0 |
| The city is considering turning part of the old train station into an art gallery. Finally, commuters can miss their train while staring at an abstract departure board. | 1 |
| A clothing brand just launched a line of pajamas designed to look like office wear. So now you can get fired and go straight back to bed without changing. | 2 |
| Couples who laugh together are more likely to stay together longer. Unless the laughter is because one of them just fell off the roof. | 3 |

We also decided that the funniness rating systems to be evaluated should output a numerical rating of 0 (Not Funny), 1 (Somewhat Funny), 2 (Funny), or 3 (Very Funny). We chose this scale mainly so that we could evaluate the systems against the JEST benchmark, to the best of our knowledge the only benchmark available for this particular funniness-rating task (Toplyn & Amir, 2026). The JEST benchmark was derived from 80 short, conversational texts annotated with funniness ratings by seven comedy writers with over 120 years of combined experience writing jokes for American TV shows. The JEST texts have also been rated for originality by professional comedians (Amir et al., 2026). The four-point scale used by JEST, similar to that used by Braslavski et al. (2018) and Hossain et al. (2019), seemed to span a sufficiently broad range of perceived funniness without demanding unrealistically precise predictions of perceived funniness; the distribution of texts in the JEST benchmark by funniness rating is 0: 25 per cent; 1: 21 per cent; 2: 33 per cent; 3: 21 per cent. A rating system that registers four levels of funniness could control the humour reactions of a conversational AI system in a relatively humanlike way. For example, if a conversational AI system equipped with a funniness rating module rated a human’s response to its utterance as 0, the system wouldn’t exhibit any amusement behaviour. But as the conversational system rated the human’s responses as increasingly funny, it would react appropriately with, say, a smile, a chuckle, or a laugh (Inoue et al., 2022). See Table 1 for an example of a text in the JEST benchmark in each funniness rating category.

Given those requirements, we selected two types of funniness-rating systems for evaluation: human-powered and machine-powered. To maximise consistency, all human evaluators and LLM-based rating systems used a shared 0–3 funniness scale grounded in expected audience reaction, ranging from no reaction (0) to likely laughter (3).

## 2.1. Human crowdsourcing

The human-powered funniness-rating system that we evaluated was crowdsourcing via MTurk. To increase reliability for this highly subjective task, funniness ratings were obtained from 18 to 20 independent workers for each text in the JEST benchmark. The few texts that received fewer than 20 ratings were in HITs that were excluded from the analysis because the workers involved had failed the attention check described below; a total of 165 workers participated in rating the texts, of which four workers were excluded. This sample size of about 20 is consistent with that used for other research on joke evaluation (Trott et al., 2025). Participation was restricted to workers located in the U.S. with at least 1,000 HITs Approved and a HIT Approval Rate greater than or equal to 95 per cent. Each worker was paid the estimated equivalent of $15 USD an hour.

To minimise order bias and the fatigue effect, the workers were presented the 80 texts in the same random order as they appear in the JEST benchmark, and the texts were divided into ten HITs, each HIT consisting of eight texts plus one attention check (“This item is to verify that you are reading carefully. Please select the option for 'almost funny' (1) to show you are paying attention.”). The attention checks were included to ensure that the workers were fully engaged in their tasks. Additionally, to protect the data against pattern learning by the workers, the attention check was placed in varying positions from one HIT to the next.

The mode (or consensus) of the funniness ratings for each text became the rating for that text; the mode was used instead of the mean because the task is one of categorisation into the levels of the 0–3 scale. We report the mean and median per-text scores as well, but note that the mode indeed performs best in that it maximises agreement on $\kappa$ between the crowdsourced ratings and the expert ratings of the JEST benchmark; see Section 3. In this paper we introduce this crowdsourced dataset as LAFF: Layperson Assessments for Funniness.

The crowdsourced evaluators were given these instructions:

> You are evaluating short texts for their potential to be funny to a typical American adult audience.
>
> Please base your rating on how funny each text would be to a typical American adult audience, rather than on your own personal sense of humor.
>
> Use the following 0–3 scale:
>
> 0 = not funny (likely to get no reaction)<br>
> 1 = almost funny (might get a smile)

2 = funny (likely to get a chuckle)
3 = very funny (likely to get a laugh)

Some texts may not be intended to be funny. Please read each text carefully.

Text: “[TEXT]”

We anchored the 0–3 rating scale to concrete audience reactions (i.e., “no reaction,” “a smile,” “a chuckle,” and “a laugh”) to improve the comparability of the ratings across human and machine-powered judges.

Next, we describe the machine-powered funniness rating systems that we evaluated: Naive LLMs, humour-theory LLMs, an LLM ensemble, and Witrater.

## 2.2. Naive LLMs

Among the machine-powered rating systems we evaluated were Naive LLMs, that is, off-the-shelf LLMs that weren’t prompted with any examples or any instructions related to humour theories. These were the Naive LLMs evaluated in this study, with their providers and release dates:

**OpenAI:** GPT-3.5 Turbo (March 2023), GPT-4o (May 2024), and GPT-5.1 (November 2025).

**Anthropic:** Claude Haiku 3 (March 2024), Claude Haiku 3.5 (November 2024), Claude Haiku 4.5 (October 2025), Claude Sonnet 4 (May 2025), Claude Sonnet 4.5 (September 2025), Claude Opus 4 (May 2025), and Claude Opus 4.1 (August 2025).

**xAI:** Grok 3 (February 2025), Grok 4 (July 2025), Grok 4.1 Fast Non-Reasoning and Grok 4.1 Fast Reasoning (both November 2025).

All LLMs were accessed via API in February 2026. They were selected to represent a range between the earliest, simplest models still accessible by API and the newest, most capable models as of early 2026. GPT-4o was specifically included because it also powers the full-sized version of Witrater, the neural-symbolic hybrid AI system described in Section 2.5; using the same LLM allows an ablation study comparing the output of the LLM system with and without Witrater’s symbolic framework. GPT-4o was also included because it is a well-established LLM used in research for a range of text understanding, reasoning, and evaluation tasks, including the evaluation of humour (Byun et al., 2025; Jain et al., 2025; Loakman et al., 2025; Narad et al., 2025; Sakabe et al., 2025; Workum et al., 2025; Zangari et al., 2025; Zhou et al., 2025).

For each of the above Naive LLMs, temperature was set to 0.0 to ensure deterministic rating as much as possible. Each prompting was independent, the equivalent of starting a fresh chat for each rating with no recall of any previous texts rated. The first funniness rating that was output for each text was used in the analysis. We rejected the idea of averaging several ratings produced by a rating method for a given text because, as a component in a dialogue system, a funniness rater would only have one chance to respond to an input, and the deterministic settings should, in principle, produce the same ratings on repeated prompting.

For consistency, all the Naive LLMs-as-judges used the same funniness scale and prompt structure as the human raters, with minor clarifications omitted that were added for the human raters. The prompt used for the Naive LLM judges is in the Appendix.

## 2.3. Humour-theory LLMs

De Marez et al. (2024) treated humour detection as a binary classification task accomplished using an ensemble of classifiers, each one embodying an established theory of humour, including the Incongruity, Superiority, and Relief theories. Inspired by that work, we evaluate prompt-engineered LLM judges that rate funniness by assessing the degree to which each text embodies those three humour theories.

All single-theory LLM judges were prompted with temperature set to 0.0 and identical generation settings. Each prompting was independent and the first rating that was output for each text was used. All single-theory LLM judges also used a shared 0–3 funniness scale (0 = not funny; 3 = very funny) and parallel, theory-specific prompts constraining attention to a single humour mechanism. The prompts used for the three humour-theory LLM judges are in the Appendix.

## 2.4. LLM ensemble

We calculated the median (equal to the mode in this case) of the ratings for each text from the most recent model from each provider among those in the regression analysis (GPT-5.1, Claude-Haiku-4.5, and Grok-4). This was to test whether a panel of three LLMs could approximate the consensus ratings of the three experts represented in the JEST benchmark. This method is similar to the approaches taken by Góes et al. (2022), Jain (2025), and Verga et al. (2024).

## 2.5. Witrater

Witrater is a neural-symbolic hybrid AI system that rates the funniness of text on a scale of 0 to 3. The symbolic component is a rules-based algorithm for rating texts based on the presence of certain characteristics derived from Toplyn's (2023) Basic Joke-Writing Algorithm and Toplyn's (2021) patent for systems for recognising jokes. The neural component is the LLM GPT-4o, which carries out that rules-based algorithm guided by prompts given via the OpenAI API. We refer to this version of Witrater as Witrater-gpt-4o, or simply Witrater in the Figures.

Although the implementation details of Witrater are proprietary, its rules-based algorithm says that the funniest text has three characteristics: (1) an unexpected element at the end that (2) is somehow related to the beginning of the text, and (3) some features on a list of stylistic features of a well-crafted joke (Toplyn, 2014). These funniness characteristics are consistent with Suls's (1972) Two-Stage Model for the Appreciation of Jokes and Cartoons, which says that humans appreciate a joke in two stages: (1) we detect an incongruity, and then (2) we discover a cognitive rule that connects the incongruity to the earlier part of the text. Witrater rates the funniness of a short text based on the extent to which the text possesses those three funniness characteristics. Thus, Witrater mimics the process that humans theoretically follow when they perceive funniness in short texts.

In addition to its numerical funniness rating, Witrater also outputs a brief explanation of its rating. Here is an example:

> Input text: The library started lending out power tools along with books. Which explains why the book club now meets in the emergency room.
>
> Witrater’s output: 3–The ending is unexpected and ties back to the beginning with a humorous twist, as the book club's new meeting place is a result of the library's unusual lending policy. The text is concise, ends on the punchline, and uses wild exaggeration to create a funny image.

Other authors have used incongruity, surprisal, unexpectedness, or similarity features in their attempts at computational humour evaluation (Kalloniatis & Adamidis, 2024; Liu et al., 2018; Trott et al., 2025; Xie et al., 2021). However, to the best of our knowledge, Witrater is the first funniness rating system based on identifying an incongruity feature in tandem with a feature reflecting relatedness between the incongruity and the beginning of the text.

We evaluated the version of Witrater that was publicly accessible through the Witscript app [accessed 4 February 2026 at https://witscript.com/].

### 2.6. The hypothesis

We hypothesise that one of the machine-powered raters will achieve the closest agreement to the JEST benchmark, surpassing the performance of the crowdsourced human raters.

## 3. Results and discussion

The performance of each funniness-rating system was evaluated by measuring the degree of agreement between the system’s predicted funniness ratings and the expert JEST ratings across the 80 texts in the benchmark. We evaluate system performance using the primary evaluation metric of the JEST benchmark, quadratic weighted Cohen’s $\kappa$, which accounts for the ordinal structure of the 0–3 scale and penalises larger disagreements more heavily. We additionally report Spearman’s $\rho$, to capture rank-order consistency between system predictions and benchmark ratings. Unweighted $\kappa$ was not used because it ignores graded disagreement.

### 3.1. Analysis of LAFF crowdsourced dataset

In total, 161 valid MTurk workers (after excluding four who failed attention checks, or 2.4 per cent of the initial 165 workers) rated the 80 texts in the JEST benchmark; each text received ratings from approximately 20 workers (18 or 19 for a few texts due to exclusions). The overall mean funniness rating across all texts was 1.83 ($SD = 0.35$), showing a strong central clustering around 2 ("funny") and considerably less spread than the JEST benchmark distribution ($M = 1.50$, $SD = 1.09$).

When comparing how aggregation methods used for the LAFF dataset affect agreement with the JEST benchmark, the mean funniness score resulted in the strongest rank-order correlation (Spearman’s $\rho = .71$, $p < .001$), outperforming the median ($\rho = .66$) and mode ($\rho = .60$, 95% CI [.45, .72]), indicating that the mean best preserves the relative ordering of text funniness.

However, for absolute scale agreement using quadratic-weighted Cohen's $\kappa$, the pattern reversed: the mode achieved the highest agreement (.47, 95% CI [.31, .60]), followed by the mean (.34) and median (.32). In subsequent analyses, we use the mode as the LAFF index.

Figure 1 shows that the crowdsourced raters represented by the LAFF dataset performed more poorly against the expert benchmark than most of the machine-powered funniness raters did.

*Discussion.* Apparently, the non-expert raters represented in the LAFF dataset were much more reluctant to give extreme ratings of 0 (“not funny”) and 3 (“very funny”) than the expert raters represented in the JEST benchmark were. The dissociation between the two agreement metrics suggests that the crowd's compressed central tendency pulls the mean and median toward the middle of the scale, while the mode, being less sensitive to this compression, better reproduces the JEST benchmark's broader range of categorical funniness judgements. Theoretically, the mode captures the most common funniness judgement among crowd workers, making it the natural reference for non-expert consensus. Methodologically, it is also the most conservative choice on $\kappa$, our primary metric: by adopting the aggregation method that results in the highest agreement with the expert benchmark ($\kappa = .47$), we reduce the likelihood that LLMs would outperform the crowdsourced human baseline. On Spearman’s $\rho$, however, the mode lowers the human baseline ($\rho = .60$) relative to the mean ($\rho = .71$); the best-performing systems in this study—Witrater ($\rho = .77$), the LLM ensemble ($\rho = .77$), and the best Naive LLMs ($\rho = .78$)—numerically exceed the mean-based baseline as well, although those differences are not statistically significant. The finding that the crowdsourced raters performed more poorly than most of the machine-powered funniness raters is unsurprising, because research indicates that non-expert humans tend to be poor judges of creative works (Lamb et al., 2015), open-ended generated text (Karpinska et al., 2021), and transcripts of standup comedy (Romanowski et al., 2025).

## 3.2. Baseline LLM performance

We evaluated 14 models across three providers (OpenAI: three models; Anthropic: seven models; xAI: four models) under four prompting strategies (Naive, Incongruity, Superiority, and Relief), yielding 56 model-strategy combinations. Agreement with the JEST expert benchmark varied substantially across combinations: quadratic-weighted Cohen's $\kappa$ ranged from .11 to .75 and Spearman's $\rho$ from .22 to .78. All 56 combinations were significantly above zero on both metrics (all $ps < .05$, bootstrap). The worst-performing combination was Claude-Haiku-3 under Naive prompting ($\kappa = .11$, $\rho = .22$). The best categorical agreement was achieved by Grok-3 under Superiority prompting ($\kappa = .75$, 95% CI [.64, .82]), while the highest rank-order agreement was GPT-5.1 under Naive prompting ($\rho = .78$).

Under Naive prompting alone, $\kappa$ ranged from .11 to .74 and $\rho$ from .22 to .78. All models except Claude-Haiku-3 ($\kappa = .11$) and GPT-3.5-turbo ($\kappa = .23$) numerically exceeded the LAFF crowdsourced baseline ($\kappa = .47$), and 40 of the 56 model-strategy combinations were significantly superior to LAFF on $\kappa$ (bootstrap, $p < .05$), including 11 at $p < .001$. Agreement on Spearman's $\rho$ showed a more moderate pattern, with 26 of the 56 combinations significantly exceeding the LAFF baseline ($\rho = .60$), concentrated among the more recent models (GPT-4o, GPT-5.1, Claude-Sonnet-4, Claude-Sonnet-4.5, and Grok-3).

*Discussion.* Together, these results confirm that contemporary LLMs can achieve meaningful agreement with human expert funniness ratings, frequently exceeding that of crowdsourced, non-expert raters, particularly on categorical agreement. The weakest combinations all involve the oldest models, a pattern we examine formally in Section 3.4.

## 3.3. LLM ensemble performance

To examine whether aggregating ratings across providers could further improve agreement with the JEST expert ratings, we constructed an ensemble by taking the item-level median ratings of the top (most recent) model from each of the three providers: GPT-5.1 (OpenAI), Claude-Haiku-4.5 (Anthropic), and Grok-4 (xAI). The ensemble achieved $\kappa = .65$ (95% CI [.54, .73]) and $\rho = .77$ (95% CI [.66, .84]) under Naive prompting; results for all four prompting strategies are reported in Table 2. Cohen’s $\kappa$ was significantly above the LAFF baseline under all four prompting conditions (all $ps < .05$, bootstrap); Spearman’s $\rho$ was significantly above it under Naive and Incongruity prompting only. Notably, the LLM ensemble did not consistently outperform the best individual models: GPT-4o and GPT-5.1 achieved comparable or higher $\kappa$ under Naive prompting. It does, however, overcome GPT-5.1’s drop in performance when prompted to judge the texts using the Superiority theory of humour.

*Discussion.* Cross-provider aggregation thus does not reliably add value beyond that of the strongest individual models. The LLM ensemble does, however, offer a more stable and provider-agnostic upper bound, robust to any single model's idiosyncratic failures under specific prompting strategies, as its advantage over GPT-5.1 under Superiority prompting illustrates.

**Table 2.** Agreement between LLM ratings and the JEST expert benchmark (quadratic-weighted Cohen's $\kappa$, upper panel; Spearman's $\rho$, lower panel) across 14 models and four prompting strategies (N = 80 texts). Models are ordered from oldest to most recent within each provider. Stars indicate that the model-strategy combination significantly outperformed the LAFF crowdsourced baseline ($\kappa = .47$, $\rho = .60$) on the respective metric, as determined by a one-tailed bootstrap procedure (5,000 resamples): * $p < .05$, ** $p < .01$, *** $p < .001$. Bootstrap 95% confidence intervals for all values are reported in Appendix E.

| | | **Prompting Strategy** | | | |
|---|---|---|---|---|---|
| **Provider** | **Model** | **Naive** | **Incongr.** | **Superior.** | **Relief** |
| **Cohen's $\kappa$** | | | | | |
| OpenAI | GPT-3.5-turbo | 0.233 | 0.158 | 0.508 | 0.203 |
| | GPT-4o | 0.732 *** | 0.696 *** | 0.649 * | 0.707 *** |
| | GPT-5.1 | 0.743 *** | 0.684 ** | 0.298 | 0.630 * |
| Anthropic | Claude-Haiku-3 | 0.108 | 0.338 | 0.541 | 0.263 |
| | Claude-Haiku-3.5 | 0.619 * | 0.562 | 0.636 * | 0.595 * |
| | Claude-Haiku-4.5 | 0.567 | 0.619 ** | 0.604 * | 0.621 * |
| | Claude-Sonnet-4 | 0.672 ** | 0.684 ** | 0.723 *** | 0.729 *** |
| | Claude-Sonnet-4.5 | 0.543 | 0.590 * | 0.686 ** | 0.636 * |
| | Claude-Opus-4 | 0.608 * | 0.689 ** | 0.635 * | 0.715 *** |
| | Claude-Opus-4.1 | 0.646 * | 0.709 *** | 0.651 * | 0.733 *** |
| xAI | Grok-3 | 0.664 ** | 0.674 ** | 0.747 *** | 0.669 ** |
| | Grok-4 | 0.652 * | 0.592 * | 0.669 ** | 0.620 |
| | Grok-4.1-Fast-Non-Reasoning | 0.669 ** | 0.665 ** | 0.627 * | 0.714 *** |
| | Grok-4.1-Fast-Reasoning | 0.597 * | 0.544 | 0.521 | 0.603 |
| Ensemble | top-3 median | 0.646 ** | 0.672 ** | 0.653 * | 0.629 * |
| **Spearman's $\rho$** | | | | | |
| OpenAI | GPT-3.5-turbo | 0.335 | 0.307 | 0.696 | 0.380 |
| | GPT-4o | 0.782 ** | 0.757 ** | 0.667 | 0.740 * |
| | GPT-5.1 | 0.783 ** | 0.756 ** | 0.453 | 0.713 |
| Anthropic | Claude-Haiku-3 | 0.224 | 0.734 * | 0.721 | 0.406 |
| | Claude-Haiku-3.5 | 0.771 ** | 0.715 | 0.735 * | 0.762 ** |
| | Claude-Haiku-4.5 | 0.750 * | 0.753 ** | 0.633 | 0.682 |
| | Claude-Sonnet-4 | 0.769 ** | 0.769 ** | 0.716 | 0.771 ** |
| | Claude-Sonnet-4.5 | 0.776 ** | 0.772 ** | 0.730 * | 0.705 |
| | Claude-Opus-4 | 0.732 * | 0.711 | 0.593 | 0.757 ** |
| | Claude-Opus-4.1 | 0.770 ** | 0.715 | 0.607 | 0.770 ** |
| xAI | Grok-3 | 0.741 * | 0.699 | 0.741 * | 0.763 ** |
| | Grok-4 | 0.756 * | 0.640 | 0.674 | 0.641 |
| | Grok-4.1-Fast-Non-Reasoning | 0.692 | 0.668 | 0.654 | 0.742 * |
| | Grok-4.1-Fast-Reasoning | 0.715 | 0.630 | 0.533 | 0.665 |
| Ensemble | top-3 median | 0.770 ** | 0.755 ** | 0.637 | 0.651 |

## 3.4. Model generation and prompting strategy effects

Whereas the preceding subsections assessed each system’s agreement with the JEST benchmark, this subsection models what predicts that agreement across systems. To examine predictors of agreement with the JEST expert humour ratings, we conducted multiple regression analyses on a theoretically motivated subset of eight models, selecting three models each from OpenAI and Anthropic and two from xAI. The models were chosen to represent meaningful generational steps within each provider's lineup rather than an exhaustive sampling of available models; see Table 2 for full results across all 14 models. Predictors were model generation (model index, coded 0–2 for OpenAI and Anthropic and 0–1 for xAI, from oldest to most recent), provider (Anthropic, OpenAI, and xAI), and prompting strategy (Incongruity, Relief, and Superiority, each contrasted against Naive as reference; see Figure 1). Confidence intervals and p-values for the regression coefficients were obtained by percentile bootstrap.

The main-effects regression model was significant for Cohen's $\kappa$ ($F(6, 25) = 2.97$, $p < .05$, $R^2 = .42$, adj. $R^2 = .28$) but not for Spearman's $\rho$ ($F(6, 25) = 1.41$, $p = .25$, $R^2 = .25$, adj. $R^2 = .07$).

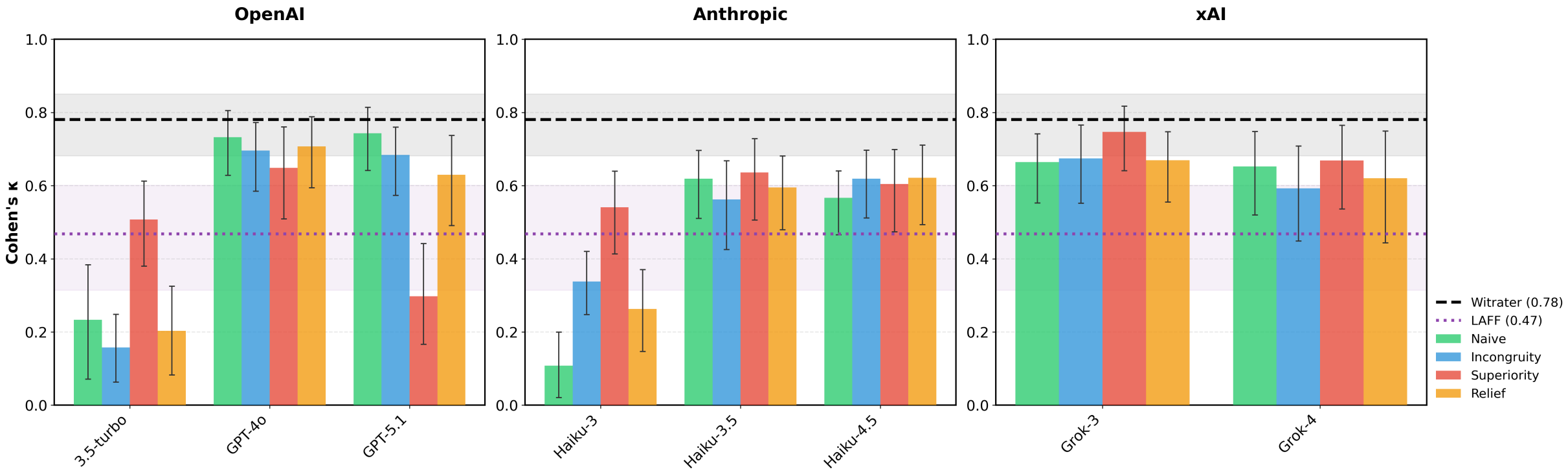

**Figure 1.** Quadratic-weighted Cohen's $\kappa$ between each LLM and the JEST expert benchmark (N = 80 texts), shown separately for three providers (OpenAI, Anthropic, and xAI) and four prompting strategies (Naive, Incongruity, Superiority, and Relief). Within each panel, models are ordered from oldest (left) to most recent (right). The dashed line indicates the performance ($\kappa = .78$) of Witrater-gpt-4o, the neural-symbolic hybrid AI system; the dotted line represents LAFF ($\kappa = .47$), the crowdsourced human baseline. Error bars are bootstrap 95% confidence intervals (5,000 resamples); shaded bands are the corresponding intervals for the Witrater and LAFF reference values.

### *3.4.1. Model generation effects*

Model generation emerged as a significant positive predictor of $\kappa$ ($b = +.13$, 95% CI [+.04, +.21]; $\beta = +.10$, 95% CI [+.03, +.16]; $p < .005$), indicating that more recent models achieved reliably better categorical agreement with the JEST expert humour ratings, independent of provider and prompting strategy. The corresponding effect on Spearman's $\rho$ was smaller and borderline ($b = +.09$, 95% CI [+.004, +.17]; $\beta = +.07$, 95% CI [+.003, +.13]; $p < .05$) and should be interpreted cautiously given the non-significant overall model.

### *3.4.2. Provider effects*

With respect to provider, xAI models showed significantly higher $\kappa$ than the reference Anthropic models ($b = +.22$, 95% CI [+.10, +.35]; $\beta = +.10$, 95% CI [+.04, +.15]; $p < .001$), whereas the OpenAI models did not differ reliably from the Anthropic models on either metric ($ps > .55$). As is apparent in Figure 2, model generation effects are driven by differences between the earliest and mid-generation models, after which performance plateaus.

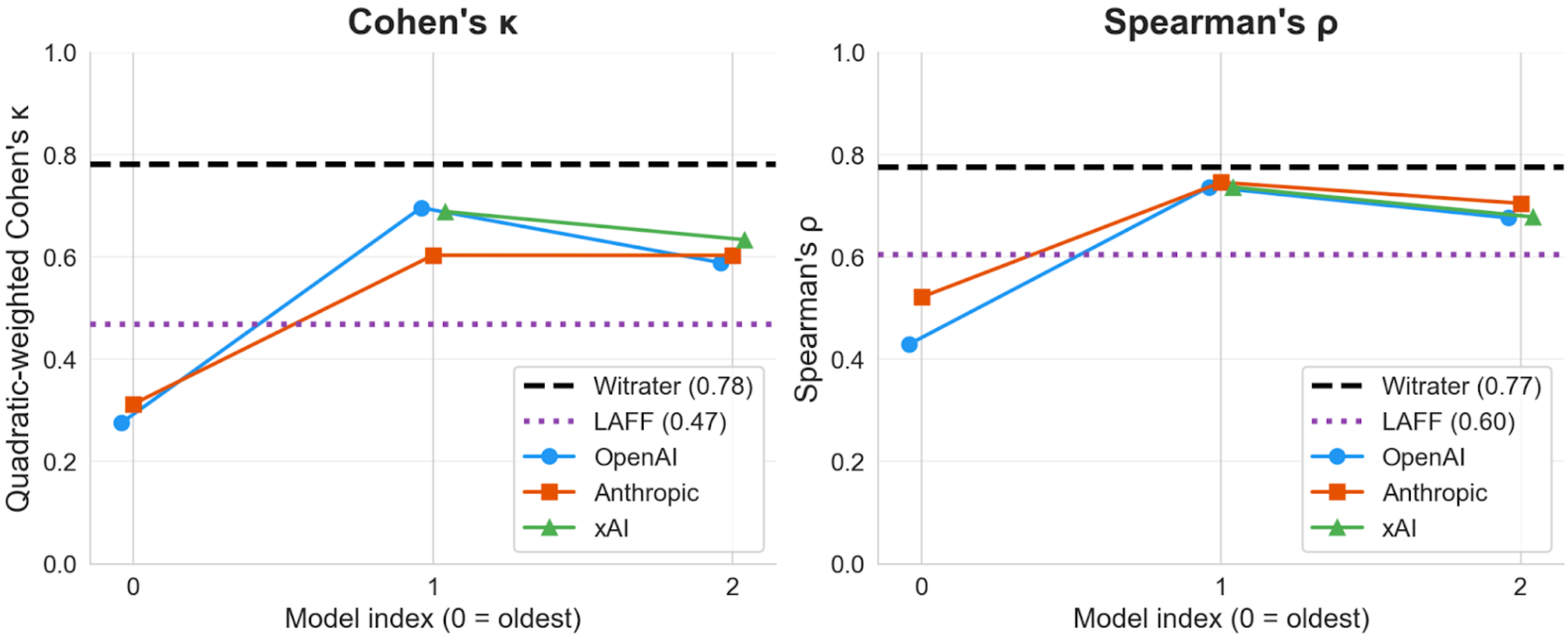

**Figure 2.** Mean agreement with the JEST expert benchmark across model generations for Cohen's $\kappa$ (left) and Spearman's $\rho$ (right). Each solid line represents one provider, with model index reflecting generational order (0 = oldest, 2 = newest); xAI is positioned at indices 1–2 to reflect the more recent release dates of Grok-3 and Grok-4. Metrics are averaged across prompting strategies. The black dashed line indicates the Witrater baseline and the purple dotted line indicates the LAFF crowdsourced human baseline.

### *3.4.3. Prompting strategy effects*

No prompting strategy significantly affected performance on either metric relative to Naive prompting. Neither Incongruity, Relief, nor Superiority framing meaningfully improved or impaired agreement on $\kappa$ or Spearman's $\rho$ (all $ps > .61$).

### *3.4.4. Interaction effects*

To determine whether improvements associated with more recent model generations varied depending on the prompting strategy, we extended the regression models by including three interaction terms (model_index × strategy), each contrasting one theory-based strategy (Incongruity, Relief, or Superiority) against the Naive baseline. For quadratic weighted Cohen’s $\kappa$, adding these interactions increased the explained variance ($R^2$ rose from .42 to .58; adjusted $R^2 = .40$), and the overall model remained statistically significant ($F(9, 22) = 3.33$, $p = .010$). The positive effect of model generation on $\kappa$ persisted ($b = +.21$, 95% CI $[+.013, +.46]$, $\beta = +.16$, 95% CI $[+.01, +.36]$, $p < .05$), as did the advantage for xAI models over the Anthropic reference ($b = +.22$, $\beta = +.10$, $p < .005$). None of the interaction terms reached conventional statistical significance. However, the model_index × Superiority interaction showed a marginally significant negative trend ($b = -.24$, 95% CI $[-.52, +.006]$, $\beta = -.13$, 95% CI $[-.28, +.003]$, $p = .065$).

For Spearman’s $\rho$, the regression analysis that included the interaction terms approached overall significance ($F(9, 22) = 2.34$, $p = .050$, $R^2 = .49$, adjusted $R^2 = .28$). Here, one interaction was clearly reliable: the model_index × Superiority term was significant ($b = -.26$, 95% CI $[-.55, -.04]$, $\beta = -.14$, 95% CI $[-.30, -.02]$, $p < .02$). This result indicates that, under Superiority prompting, more recent models displayed lower rank-order agreement with the JEST expert ratings than older models did, a reversal that did not appear under the Naive, Incongruity, or Relief prompting conditions.

*Discussion.* Overall, and perhaps not surprisingly, it appears that newer LLMs rate texts' funniness more like expert comedy writers than older LLMs do, though this improvement appears to plateau for models released in 2025 (see Figure 2). One possible explanation is that until 2025, LLMs may have gotten significantly better at evaluating creative output than older models (Kim & Oh, 2025; Kranzle & Sharratt, 2025), and that this improvement has since levelled off. These results also indicate no provider effects: the apparent xAI advantage on $\kappa$ reflects a generation effect, because xAI's oldest available model (Grok-3, released February 2025) is substantially more recent than the legacy models anchoring the lower end of the generational range for OpenAI (GPT-3.5-turbo, March 2023) and Anthropic (Claude-Haiku-3, March 2024), and both Grok models performed comparably to the Anthropic and OpenAI models released in 2025. Prompting models to judge the funniness of texts based on specific joke characteristics that these theories claim are necessary does not, on average, affect the accuracy of the models’ ratings. The Superiority interactions qualify this null result: instructing models to focus specifically on Superiority (humour arising from mockery, ridicule, or feeling superior) can interfere with the generational progress seen under other prompting approaches, potentially providing a small benefit to earlier models while hindering performance in more advanced ones. The reasons why theory-based guidance may affect the performance of models differently depending on their capability remain unclear. Because Superiority theory centres on mockery and status differences, it may give earlier models a clearer and more specific basis for making judgements. For more advanced models, however, narrowing attention to this single humour mechanism may overemphasise one aspect of humour and therefore reduce agreement with expert ratings. In contrast, prompting with Incongruity or Relief does not appear to have the same effect, perhaps because those humour mechanisms are broader and more commonly present in verbal humour (Attardo, 1994; Martin, 2007), making them less likely to distort a model’s overall evaluation.

## 3.5. Witrater performance

Witrater (powered by GPT-4o) achieved the highest $\kappa$ of all raters ($\kappa = .78$, 95% CI [.68, .85]), both human and machine, outperforming every model–strategy combination and ensemble in the study. Across the 56 individual combinations tested (14 models × 4 prompting strategies) as well as the 4 three-model ensemble configurations, none exceeded Witrater on $\kappa$, and only 3 individual combinations, GPT-5.1 / Naive ($\rho = .78$, 95% CI [.68, .85]), GPT-4o / Naive ($\rho = .78$, 95% CI [.68, .85]), and Claude-Sonnet-4.5 / Naive ($\rho = .78$, 95% CI [.66, .86]), marginally exceeded it on Spearman's $\rho$, with Witrater having $\rho = .77$, 95% CI [.64, .88]. Witrater significantly outperformed the LAFF crowdsourced human baseline on both metrics (bootstrap $p < .001$ for $\kappa$; bootstrap $p < .02$ for $\rho$).

A version of Witrater using the same algorithm but powered by the newer GPT-5.1 model was built for testing and yielded $\kappa = .69$, $\rho = .68$, which means that Witrater-gpt-4o outperformed it on both metrics. The superior performance of the GPT-4o version was statistically significant (bootstrap $p < .05$ for $\kappa$ and for $\rho$).

*Discussion.* Witrater's advantage is clearest on the primary evaluation metric, reflecting categorical agreement; on rank-order agreement it is essentially tied with the best Naive LLMs (Witrater $\rho = .77$; GPT-5.1 and GPT-4o $\rho = .78$). It is possible that Witrater outperforms Naive LLMs because naive prompting by itself isn’t enough to lead an LLM to match evaluations of creativity by human experts (Kranzle & Sharratt, 2025). Witrater incorporates a blueprint, devised by a domain expert, for what makes a text funny; the system doesn’t merely rely on what it has learned about funniness by recognising patterns in preexisting jokes. It is also possible that Witrater outperforms the three humour-theory LLMs because its blueprint for funniness is based on a more robust humour theory that recognises the need for a funny text to have both an incongruity feature and also substantial relatedness between the incongruity and the beginning of the text. The weaker performance of the GPT-5.1 version may reflect that the Witrater algorithmic pipeline was optimised for GPT-4o and that, based on anecdotal evidence, GPT-4o tends to adhere to prompt constraints better than later model generations.

## 4. Contributions

This paper provides the following:

- Evidence that a neural-symbolic hybrid AI system can match the funniness ratings of expert human joke writers more closely than both a purely neural system and humans crowdsourced from a widely-used platform, Amazon Mechanical Turk.
- Evidence that contemporary, off-the-shelf LLMs can achieve meaningful agreement with human expert funniness ratings, frequently exceeding that of human raters recruited via Amazon Mechanical Turk.
- Evidence that incorporating some individual humour theories in the prompts of LLMs has little to no effect on their funniness rating performance compared to that of Naive LLMs.
- Evidence that a machine-powered funniness rating system could be used in place of crowdsourced human raters to rate some outputs of automated joke generators effectively and inexpensively in some contexts, potentially accelerating their development.

## 5. Conclusion

Machine-powered rating systems can rate the perceived funniness of short texts more like a benchmark of human experts than human raters recruited through a widely-used crowdsourcing platform can. These findings are promising but preliminary, and may apply only to short, well-formed, two-part conversational texts that draw on general knowledge, such as those in the JEST benchmark. A machine-powered funniness rater that closely aligns with the humour perception of typical humans would enable a conversational AI system to respond with an appropriately scaled humour reaction when a typical user says something funny. Paired with an automatic joke generator, an automatic funniness rater could enable a conversational AI system like a chatbot to strike typical humans as having a humanlike sense of humour, potentially making the chatbot more likeable and enhancing its interactions with users.

## 6. Limitations

This work has the following limitations:

- The JEST benchmark reflects three experts’ consensus of the perceived funniness of only 80 conversational texts in American English. The 80 texts may not represent the full range of joke structures, genres, or comedic styles. The funniness rating systems evaluated in this paper may perform differently against other benchmarks. Given the benchmark's small size, small differences between systems, such as those among the top-ranked models on $\rho$, fall within the bootstrap confidence intervals and should not be interpreted as meaningful.
- This work treats the aggregated expert judgements in the JEST benchmark as a practical reference standard for funniness as perceived by a substantial segment of the U.S. adult population, but such judgements do not constitute an objective ground truth.

- The crowdsourced evaluation of the texts incorporates the ratings of only 18–20 workers recruited via Amazon Mechanical Turk; given the subjective nature of humour, a different group of workers, perhaps crowdsourced a different way, might arrive at somewhat different consensus ratings.
- Only a limited number of LLMs and prompts were evaluated in this paper. Other combinations of LLMs and prompts may perform better, including LLMs with different theory-specific prompts and LLMs fine-tuned on large datasets of annotated conversational texts.
- Researchers may be unable to duplicate the Witrater system because most details of its implementation are proprietary. However, Witrater is publicly available through the Witscript website [https://witscript.com/], although currently only to users in the United States because of uncertainty surrounding international AI regulations. This availability allows researchers to use and evaluate the same system and replicate its outputs, provided that its underlying implementation remains unchanged.
- This study focuses on verbal humour, so its conclusions may not apply to multimodal humour, which combines words with images or videos and is beyond the scope of this paper.
- This work only studies perceived funniness in the context of typical American adults having conversations in American English. Because humour can depend on language, cultural knowledge, social norms, and shared references, our findings may not generalise to other linguistic or cultural contexts. Acknowledging that humour is highly subjective and context-dependent, we make no attempt to deal with rating funniness as perceived by every individual in every cultural or conversational context, a limitation that suggests numerous directions for future work.

## Competing interests

Joe Toplyn is the owner of Twenty Lane Media, LLC, which develops Witscript and Witrater. The statistical analyses comparing the rating systems were conducted by Ori Amir, who declares no competing interests.

## Appendix

### A. Naive LLM judge

**System message:**
You are evaluating short texts for their potential to be funny to a typical American adult audience.

Use the following 0–3 scale:

0 = not funny (likely to get no reaction)
1 = almost funny (might get a smile)
2 = funny (likely to get a chuckle)
3 = very funny (likely to get a laugh)

**User message:**
Text: {{text}}

Output only the numeric rating.

## B. Incongruity LLM judge

**System message:**
You are evaluating short texts for their potential to be funny to a typical American adult audience.

Rate the following text on a 0–3 scale based on how strongly it embodies incongruity (i.e., humor arising from a surprising or unexpected element).

0 = no noticeable incongruity (likely to get no reaction)
1 = weak or predictable incongruity (might get a smile)
2 = clear incongruity (likely to get a chuckle)
3 = strong incongruity (likely to get a laugh)

**User message:**
Text: {{text}}
Output only the numeric rating.

## C. Superiority LLM judge

**System message:**
You are evaluating short texts for their potential to be funny to a typical American adult audience.

Rate the following text on a 0–3 scale based on how strongly it embodies superiority (i.e., humor arising from mockery, ridicule, or feeling superior to a person or character).

0 = no noticeable superiority (likely to get no reaction)
1 = weak superiority (might get a smile)
2 = clear superiority (likely to get a chuckle)
3 = strong superiority (likely to get a laugh)

**User message:**
Text: {{text}}
Output only the numeric rating.

## D. Relief LLM judge

**System message:**
You are evaluating short texts for their potential to be funny to a typical American adult audience.

Rate the following text on a 0–3 scale based on how strongly it embodies relief (i.e., humor that eases psychological or social tension, often by playfully addressing sensitive or uncomfortable topics).

0 = no noticeable relief (likely to get no reaction)
1 = weak relief (might get a smile)

2 = clear relief (likely to get a chuckle)
3 = strong relief (likely to get a laugh)

**User message:**
Text: {{text}}
Output only the numeric rating.

## E. Bootstrap confidence intervals

**Table E1.** Bootstrap 95% confidence intervals (5,000 resamples of the 80 texts) for quadratic-weighted Cohen's $\kappa$ (upper panel) and Spearman's $\rho$ (lower panel) for each model–strategy combination, the LLM ensembles, Witrater, and the LAFF baselines. Cells show the point estimate followed by the interval in brackets. For the LAFF mean, $\kappa$ is computed on the mean rounded to the nearest category.

| | | Prompting Strategy | | | |
|---|---|---|---|---|---|
| **Provider** | **Model** | **Naive** | **Incongruity** | **Superiority** | **Relief** |
| **Cohen's $\kappa$ (quadratic-weighted)** | | | | | |
| OpenAI | GPT-3.5-turbo | .233 [.07, .38] | .158 [.06, .25] | .508 [.38, .61] | .203 [.08, .33] |
| | GPT-4o | .732 [.63, .81] | .696 [.58, .77] | .649 [.51, .76] | .707 [.59, .79] |
| | GPT-5.1 | .743 [.64, .81] | .684 [.57, .76] | .298 [.17, .44] | .630 [.49, .74] |
| Anthropic | Claude-Haiku-3 | .108 [.02, .20] | .338 [.25, .42] | .541 [.41, .64] | .263 [.15, .37] |
| | Claude-Haiku-3.5 | .619 [.51, .70] | .562 [.42, .67] | .636 [.51, .73] | .595 [.48, .68] |
| | Claude-Haiku-4.5 | .567 [.47, .64] | .619 [.51, .70] | .604 [.47, .70] | .621 [.49, .71] |
| | Claude-Sonnet-4 | .672 [.56, .75] | .684 [.57, .76] | .723 [.60, .80] | .729 [.62, .80] |
| | Claude-Sonnet-4.5 | .543 [.46, .61] | .590 [.49, .66] | .686 [.56, .77] | .636 [.51, .72] |
| | Claude-Opus-4 | .608 [.49, .70] | .689 [.57, .78] | .635 [.47, .76] | .715 [.61, .79] |
| | Claude-Opus-4.1 | .646 [.54, .73] | .709 [.59, .80] | .651 [.49, .77] | .733 [.63, .81] |
| xAI | Grok-3 | .664 [.55, .74] | .674 [.55, .77] | .747 [.64, .82] | .669 [.56, .75] |
| | Grok-4 | .652 [.52, .75] | .592 [.45, .71] | .669 [.54, .77] | .620 [.44, .75] |
| | Grok-4.1-Fast-Non-Reasoning | .669 [.54, .76] | .665 [.53, .76] | .627 [.47, .76] | .714 [.60, .80] |
| | Grok-4.1-Fast-Reasoning | .597 [.47, .69] | .544 [.40, .66] | .521 [.32, .67] | .603 [.43, .72] |
| Ensemble | top-3 median | .646 [.54, .73] | .672 [.56, .75] | .653 [.52, .75] | .629 [.49, .73] |
| Reference | Witrater-gpt-4o | .781 [.68, .85] | | | |
| | Witrater-gpt-5.1 | .688 [.56, .79] | | | |
| | LAFF (MTurk mode) | .468 [.31, .60] | | | |
| | LAFF (MTurk mean) | .342 [.22, .45] | | | |
| **Spearman's $\rho$** | | | | | |
| OpenAI | GPT-3.5-turbo | .335 [.09, .56] | .307 [.12, .47] | .696 [.55, .81] | .380 [.17, .54] |
| | GPT-4o | .782 [.68, .85] | .757 [.64, .84] | .667 [.50, .80] | .740 [.60, .84] |
| | GPT-5.1 | .783 [.68, .85] | .756 [.64, .84] | .453 [.26, .63] | .713 [.56, .83] |
| Anthropic | Claude-Haiku-3 | .224 [.04, .39] | .734 [.58, .84] | .721 [.59, .81] | .406 [.22, .56] |
| | Claude-Haiku-3.5 | .771 [.66, .84] | .715 [.59, .81] | .735 [.61, .82] | .762 [.65, .84] |
| | Claude-Haiku-4.5 | .750 [.62, .84] | .753 [.63, .84] | .633 [.46, .76] | .682 [.51, .80] |
| | Claude-Sonnet-4 | .769 [.66, .84] | .769 [.66, .84] | .716 [.56, .83] | .771 [.66, .85] |
| | Claude-Sonnet-4.5 | .776 [.66, .86] | .772 [.66, .85] | .730 [.57, .83] | .705 [.55, .81] |
| | Claude-Opus-4 | .732 [.60, .82] | .711 [.55, .82] | .593 [.39, .76] | .757 [.63, .84] |
| | Claude-Opus-4.1 | .770 [.66, .84] | .715 [.55, .83] | .607 [.39, .77] | .770 [.65, .85] |
| xAI | Grok-3 | .741 [.60, .83] | .699 [.55, .81] | .741 [.59, .84] | .763 [.64, .84] |
| | Grok-4 | .756 [.64, .84] | .640 [.48, .77] | .674 [.50, .80] | .641 [.45, .79] |
| | Grok-4.1-Fast-Non-Reasoning | .692 [.52, .81] | .668 [.48, .80] | .654 [.48, .80] | .742 [.59, .84] |
| | Grok-4.1-Fast-Reasoning | .715 [.58, .81] | .630 [.46, .75] | .533 [.31, .71] | .665 [.48, .80] |
| Ensemble | top-3 median | .770 [.66, .84] | .755 [.63, .84] | .637 [.45, .77] | .651 [.47, .78] |
| Reference | Witrater-gpt-4o | .774 [.64, .88] | | | |
| | Witrater-gpt-5.1 | .685 [.51, .82] | | | |
| | LAFF (MTurk mode) | .604 [.45, .72] | | | |
| | LAFF (MTurk mean) | .706 [.54, .82] | | | |